%% file: main.tex
\documentclass[10pt]{article}
\PassOptionsToPackage{dvipsnames,svgnames,x11names}{xcolor}  
\usepackage{colab}
\usepackage{lipsum}  

\usepackage{mathrsfs}          
\usepackage{dsfont}            
\usepackage{bbm}               
\usepackage{upgreek}           
\usepackage{siunitx}           

\usepackage{threeparttable}    
\usepackage{longtable}         
\usepackage{rotating}          
\usepackage{adjustbox}         
\usepackage{placeins}          

\usepackage{tabularx}           
\usepackage{colortbl}           
\usepackage{multirow}           
\usepackage{array}              
\usepackage{makecell}           
\usepackage{diagbox}            
\usepackage{changepage}         

\usepackage[normalem]{ulem}    
\usepackage{fancyvrb}           
\usepackage{wasysym}            

\usepackage{pgfplots}          
\pgfplotsset{compat=1.18}

\usepackage{lineno}             
\usepackage{ifdraft}            

\usepackage{afterpage}          
\usepackage{pdflscape}          

\usepackage{bookmark}           

\usepackage{textcomp}           
\usepackage{ragged2e}           

\usepackage{calc}               

\usepackage{environ}            
\usepackage{xpatch}             
\usepackage{ifthen}             

\title{Rehearse Before You Act: Closed-Loop Scene Reconstruction for Robotic Manipulation}

\author{%
  Yang Yi$^{1,*}$ \quad
  Heqing Yang$^{1,*}$ \quad
  Haojun Xu$^{1}$ \quad
  Linjiang Huang$^{1}$ \quad
  Si Liu$^{1}$ \\[6pt]
  {\normalsize $^{1}$Colab, Beihang University} \\[3pt]
  {\small $^{*}$Equal contribution}
}

\labname{Colab}
\institution{}
\colabdate{November 2026}
\paperurl{https://colalab.net/projects/stagecraft/}
\githuburl{https://github.com/yy-yi/StageCraft}

\colabrunningtitle{Rehearse Before You Act: Closed-Loop Scene Reconstruction for Robotic Manipulation}

\begin{document}

\maketitle
\vspace{-0.35cm}

\noindent\begin{minipage}{\textwidth}
  \centering
  \includegraphics[width=0.95\linewidth]{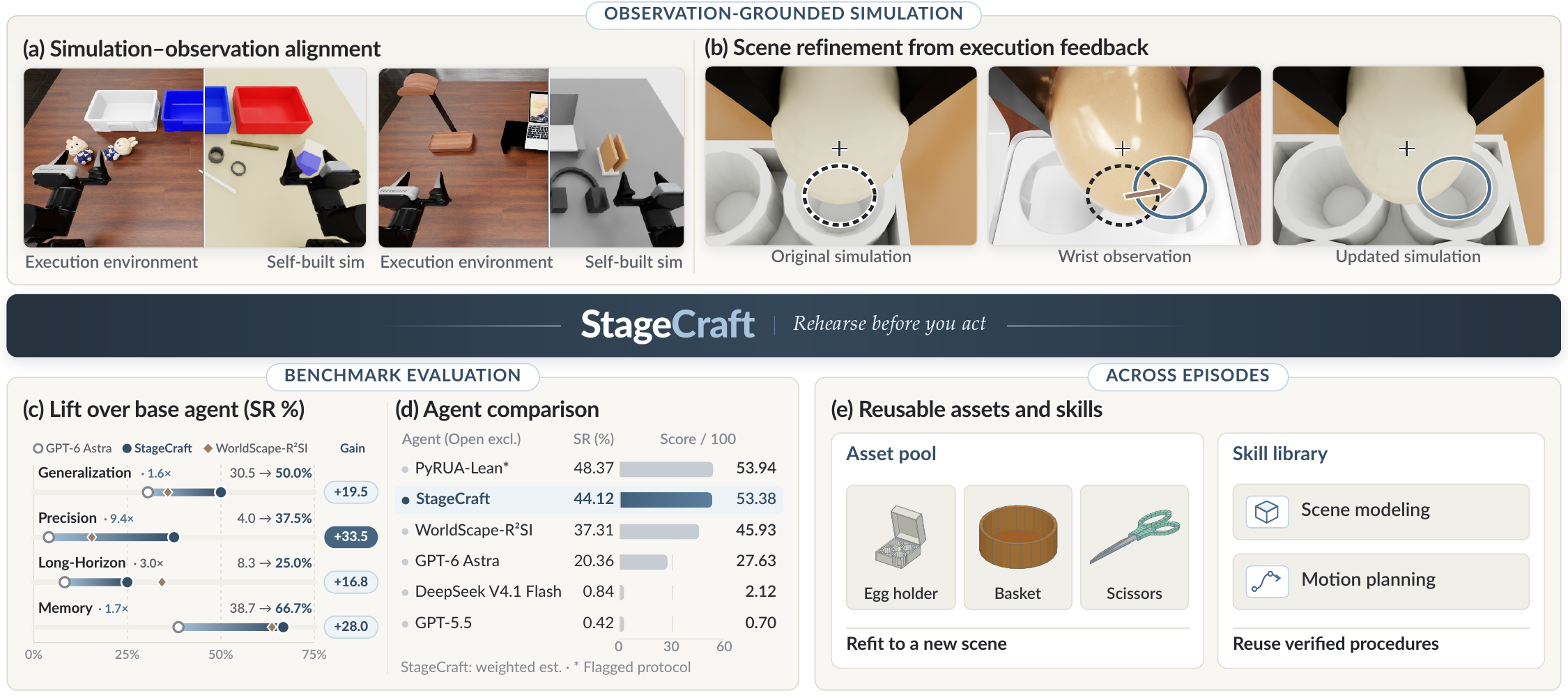}
  \captionof*{figure}{\textbf{StageCraft at a glance.}
    (a) Head-camera views from the execution environment and the reconstructed sandbox. The execution environment can be a simulator or a physical setup; the examples shown use native simulation. (b) Feedback corrects scene poses.
    (c) Success rate lift from GPT-6 Astra to StageCraft. (d) Benchmark agent comparison.
    (e) Assets refit to new scenes, and verified skills enter the library.}
\end{minipage}\par\vspace{4pt}

\begin{colababstract}
\small\linespread{0.96}\selectfont\setlength{\parskip}{3pt}
Foundation models are evolving from digital agents that use reasoning and tools to complete multi-step tasks into agents for Physical AI. In physical environments, success depends on understanding three-dimensional scenes to select feasible motions and anticipate their effects. Recent frontier models, including GPT-6 Astra and Claude Fable 5.2, have demonstrated manipulation from camera observations in simulation. Yet the spatial assumptions behind a proposed motion often remain implicit, making candidate actions difficult to inspect or evaluate before execution. We present StageCraft, a training-free agentic framework that makes spatial reasoning explicit through a rehearse-then-execute paradigm for robot manipulation. It iteratively reconstructs a task-relevant articulated 3D scene from RGB views, estimated depth, object masks, camera calibration, and robot state, and then uses the scene as a resettable sandbox to rehearse candidate motions before executing them on the robot.
When a rehearsal fails, the agent inspects the failure and revises the action or the scene before replanning. A trajectory is sent to the robot only after task-specific review, verification that the source observation is still current, and checks that commanded velocities remain within limits. The robot executes the approved trajectory under guard, and the resulting observations inform the next scene update. StageCraft’s harness also maintains reusable pools of reconstructed assets, articulated models, and skills, adding or updating entries only when accumulated rehearsal and execution evidence supports their validity. Later tasks can retrieve these assets and procedures when the workspace or manipulation recurs.
On 46 benchmark instances across 34 task families, StageCraft succeeds on 21 (45.65\%) and achieves an instance-averaged native terminal score of 54.02/100 using RGB-estimated depth from Depth Anything~3. Of all recorded control steps, 61.6\% took place in rehearsal. Compared with Agent-as-Policy on shared successes, StageCraft cuts arm-movement commands by 55.7\% and memory-task native steps by 12.0\%. We expect this rehearsal-based approach to support practical deployment in semi-fixed domains such as flexible manufacturing and robotic retail, where recurring tasks benefit from accumulated scene and skill knowledge.

\vspace{2pt}
\noindent\colablinks
\end{colababstract}

\vspace{0.4cm}

\input{sections/introduction}

\FloatBarrier

\input{sections/related_work}

\input{sections/method}

\input{sections/experiments}

\section{Discussion}

The native evaluator distinguishes progress from task completion. For example, the long-horizon group contains six episodes with positive scores but only two successes. A rehearsal can validate a grasp or another local objective while later steps remain unresolved. This distinction matters when selecting a candidate for execution: passing a segment review is evidence about that segment, whereas success is scored on the resulting task state.

The 46 episodes cover one layout and seed per entry under a unified DA3 bimanual configuration. They establish what the system achieved with calibrated RGB views and estimated depth under those conditions. Testing whether cross-episode experience accumulation reduces setup time or improves success requires repeated tasks with and without access to a growing shared library.

\section{Conclusion}
We presented StageCraft, a training-free manipulation agent framework that makes 3D spatial reasoning explicit through a closed-loop ``rehearse before you act'' paradigm: the agent reconstructs a task-relevant, articulated 3D scene from camera observations as a resettable physics sandbox, rehearses and revises candidate actions before dispatching trajectories that pass task-specific review, source-identity verification, and command-velocity limits, and accumulates reusable assets and verified skills across tasks. On RoboDojo, using calibrated RGB views with Depth Anything~3 depth estimates and zero task-specific training, StageCraft solves 21 of 46 instances spanning 34 task families (45.65\% micro success rate, 54.02/100 mean terminal score), more than doubles the four-capability macro success rate of its base model GPT-6 Astra (from 20.36\% to 44.79\%), and achieves a leading 50.00\% success rate on Generalization; meanwhile, it shifts 61.6\% of all control steps into the resettable sandbox, cuts direct robot arm-movement commands by 55.7\% on paired shared successes versus Agent-as-Policy (13.2 vs.\ 29.8 per episode), and uses 12.0\% fewer native control steps on jointly solved memory tasks.

Beyond benchmark evaluation, because depth estimation, articulated reconstruction, and physics rehearsal operate directly on arbitrary camera observations without requiring pre-built maps, simulator ground-truth depth, or fixed task templates, StageCraft extends naturally to flexible manufacturing workcells, robotic retail, and human--robot collaborative environments where physical trial-and-error is costly or safety-critical. Combining explicit pre-execution safety guardrails with a growing pool of reusable 3D assets and verified skills, it serves as a model-agnostic 3D pre-execution verification harness whose practical impact scales directly with advances in frontier foundation models.

{\small
\bibliographystyle{plainnat}
\bibliography{references}
}

\appendix
\input{sections/experiment_details}

\end{document}

%% file: sections/introduction.tex
\section{Introduction}
\label{sec:introduction}

\begin{figure*}[t]
  \centering
  \includegraphics[width=\textwidth]{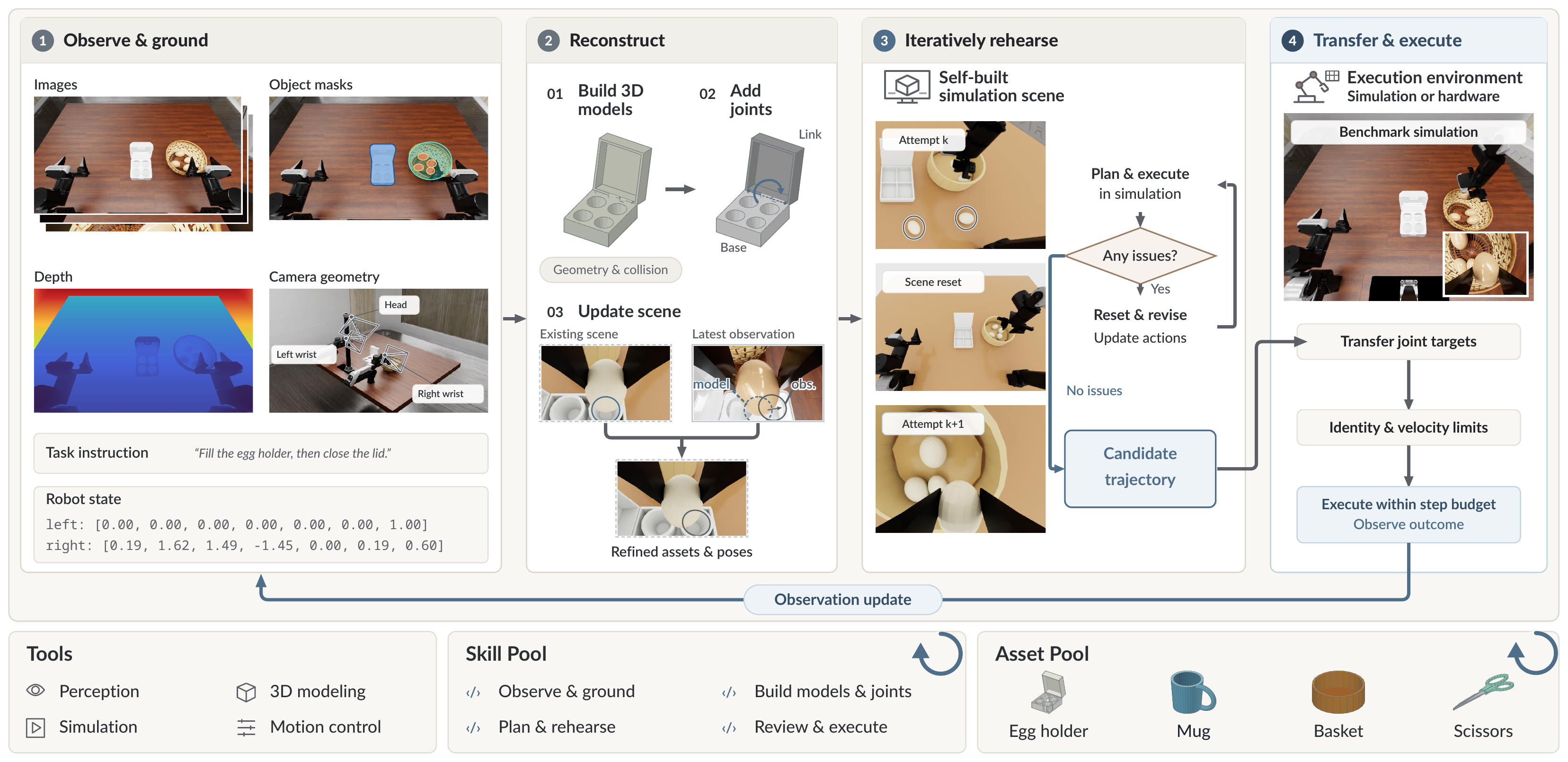}
  \caption{\textbf{StageCraft: observation-driven reconstruction and rehearsal-gated execution.}
  The agent builds and updates a sandbox from observations, rehearses candidate actions, and sends reviewed trajectories to the execution environment. This environment may be a simulator or a physical robot. The egg-holder example shows execution in the benchmark simulator. New observations close the loop, while the tools, skill pool, and asset pool support subsequent trials.}
  \label{fig:eva-env-rsi-architecture}
\end{figure*}

Physical AI brings foundation models into environments where actions change the physical world. In robot manipulation, vision-language-action (VLA) policies map observations directly to actions, with large-scale demonstrations supporting increasingly general behaviors~\citep{brohan2023rt2,octoteam2024octo,kim2024openvla,liu2024rdt,black2024pi0,physicalintelligence2025pi05,openxembodiment2023,bharadhwaj2023roboagent}. The field is also moving toward world-action models (WAMs)~\citep{yang2023unisim,zhou2024robodreamer}, which model how actions affect the world, and agentic systems that reason over tasks, use tools, and compose skills~\citep{liang2023codeaspolicies,wang2023voyager}. Despite their different formulations, these approaches share a requirement: successful physical action depends on understanding three-dimensional scenes, recognizing object affordances, selecting feasible motions, and anticipating their effects. This requirement becomes especially important when the scene or task differs from those represented in training data~\citep{ma2024vlasurvey}.

Recent frontier models, including GPT-6 Astra and Claude Fable 5.2, can use camera observations to perform manipulation tasks in simulation~\citep{zhang2026astrapolicy,anthropic2026fable}. Agent frameworks have used such models to generate zero-shot action sequences~\citep{pyrualean2026,hexashell2026}. However, this spatial knowledge often remains implicit in the proposed motions. A plausible action sequence does not expose the geometric assumptions behind it, show whether the motion is feasible in the current scene, or predict how the scene will change. Without a way to test these assumptions in advance, the robot becomes the first place where a candidate motion is evaluated. When execution fails, it can be difficult to determine whether the cause was an inaccurate scene model, an infeasible motion, or an incorrect action plan. Such unverified motions can waste execution time, damage objects or hardware, and pose safety risks to nearby people.

Recent work has incorporated world models into robotics to predict how actions may change the environment and to support closed-loop interaction~\citep{zhou2606tau0}. These models help agents anticipate action outcomes, but accurately representing the geometry of a specific task scene and maintaining scene consistency across predicted states remain challenging. As a result, predicted future states may not provide a sufficiently precise and coherent 3D representation of the current environment for inspecting a motion's geometric assumptions or diagnosing mismatches. This motivates a complementary approach that explicitly reconstructs the task-relevant scene as an editable 3D environment in which candidate motions can be rehearsed and evaluated.

Inspired by coding agents that test and debug generated programs before deployment~\citep{chen2023selfdebug}, we propose StageCraft, a training-free manipulation system built on foundation-model agents and 3D scene reconstruction. StageCraft reconstructs a task-relevant articulated scene from observations and uses it as a resettable simulation sandbox. The agent rehearses candidate motions in this scene, inspects failures, and revises the action or the scene before replanning. Only trajectories that pass task-specific review, verification that the source observation is still current, and velocity-limit checks are sent to the robot. Execution observations then inform subsequent scene updates. By grounding rehearsal in an explicit reconstruction of the observed environment, StageCraft aims to make candidate actions easier to inspect before execution and improve task reliability.

We evaluate StageCraft without task-specific training across 46 RoboDojo manipulation instances, achieving a 45.65\% success rate and a 54.02 average terminal score while shifting most trial-and-error into the resettable sandbox. Because candidate motions are filtered in simulation before deployment, StageCraft substantially reduces the number of arm-movement commands issued directly to the robot: on matched successful episodes, it averages 13.2 \texttt{move} segments compared with 29.8 arm-movement primitives for Agent-as-Policy~\citep{jia2026agentpolicy}---while also using fewer native control steps on jointly solved memory tasks---and requires markedly fewer direct motion commands than direct GPT-6 Astra policies or HexaShell~\citep{hexashell2026}. By pairing pre-execution rehearsal with per-subgoal observation and safety gating, StageCraft keeps direct robot interaction concise and verifiable; full benchmark results and cross-baseline motion-command comparisons are detailed in \cref{sec:experiments} (\cref{tab:move-comparison}).

More broadly, we hope this rehearse-before-act paradigm offers the community a new research path for verifiable embodied reasoning, supporting practical deployment in flexible manufacturing, robotic retail, and safety-critical human--robot workspaces where physical trial-and-error is costly.

%% file: sections/related_work.tex
\section{Related Work}
\label{sec:related-work}

StageCraft brings together programmatic robot agents, interactive scene
reconstruction, simulation-guided planning, and reusable experience. The relevant
distinction is how these capabilities are connected during execution: an agent
constructs a task-relevant scene from the current observation, rehearses a bounded
action segment, and transfers the reviewed joint targets to the source task.

\subsection{Foundation-Model Robot Agents}

Language models can express robot behavior through executable programs.
Code as Policies composes perception and control APIs into generated policies,
while ProgPrompt structures task programs around available actions, objects,
and execution checks~\citep{singh2023progprompt}.
Feedback is already central to this literature: Inner Monologue incorporates
success signals and scene descriptions into replanning~\citep{huang2023innermonologue}.
Geometric grounding further connects language to continuous control. VoxPoser
constructs composable 3D value maps for closed-loop trajectory synthesis, and
ReKep repeatedly solves relational keypoint constraints as the observed scene
changes~\citep{huang2023voxposer,huang2025rekep}.

Recent robot coding harnesses provide richer interfaces for observation,
execution, and recovery. PyRUA-Lean exposes robot primitives through Python
cells with conditional execution and selective observation.
HexaShell combines persistent Python execution with task skills and
dry-run checks for reachability, paths, step cost, and
proximity. Its execution sandbox isolates a Python worker,
which is distinct from simulating interactions in a reconstructed physical scene.
Auriga adds camera-aligned trajectory previews, execution-divergence detection,
and recovery from the current state~\citep{wang2026auriga}. These systems establish
substantial precedents for feedback and action checking. StageCraft focuses on
an additional execution resource: a separate, resettable physical scene in which
the agent can inspect the consequences of candidate interactions before source
execution.

\subsection{Interactive Scene and Articulation Reconstruction}

Real-to-sim reconstruction makes observed environments available for robot
learning. RialTo combines reconstructed meshes with human-specified articulation
and physical properties, then uses simulation to robustify manipulation
policies~\citep{torne2024rialto}. Re$^3$Sim combines collision geometry with
Gaussian-splat and mesh rendering to generate high-fidelity demonstrations for
imitation learning~\citep{han2026re3sim}. These approaches show how reconstructed
environments can support policy learning and transfer; visual realism and
large-scale training-data generation are different objectives from checking the
next action in the current task.

Articulated reconstruction supplies the movable structure needed for such
interaction. URDFormer predicts articulated simulation structures from images,
and Real2Code reconstructs object parts and generates articulation code from
geometric descriptions~\citep{chen2024urdformer,mandi2025real2code}.
Articulate-Anything uses vision-language actor--critic feedback to refine link
placement and joints, while Articulate AnyMesh converts rigid meshes into
articulated assets~\citep{le2025articulate,qiu2025anymesh}. Both connect
the resulting assets to downstream robot learning. SceneAgent extends agentic
conversion to 3D and 4D captures, coordinating segmentation, physical modeling,
articulation, and simulator-based inspection and repair~\citep{hollis2026sceneagent}.
Automatic articulation and iterative scene correction are thus established
capabilities. Our framework instead uses task-relevant geometric approximations
and explicit joints inside a running observation--rehearsal--execution loop,
updating the scene when the next action segment requires additional evidence or
detail.

\subsection{Simulation-Guided Planning and Refinement}

Predicting action consequences can use either a learned dynamics representation
or an explicitly instantiated simulator. V-JEPA~2-AC learns an action-conditioned
latent predictor and plans toward image goals~\citep{assran2025vjepa2}. Scan,
Materialize, Simulate (SMS) instead reconstructs geometry, estimates material
properties, and optimizes candidate actions in physics simulation before target
execution~\citep{elhafsi2025sms}. StageCraft uses the latter type of explicit
representation: editable geometry, collision shapes, and joints loaded into a
physics engine. Its planner can use inverse kinematics or cuRobo, while rendered
outcomes provide evidence for agent review and revision.

Internal rehearsal and failure-driven refinement also have close precedents.
GaP refines computation-graph structure and skill parameters through parallel
simulation trials for variational automation~\citep{chen2026gap}. Its formulation
assumes a known workcell and object models. RoboSimStudio further enables humans
and coding agents to construct and revise simulations from observed behavior;
its agentic real-to-sim-to-real study combines video-based scene construction,
GaP policy refinement, hardware execution, and correction from real-world
failure~\citep{chen2026robosimstudio}. These results already connect agent-authored
simulation with iterative robot behavior improvement. StageCraft organizes a
more specific task-time protocol: rehearsal starts from the current source
state, failed sandbox trials can be reset and revised, and a passing scoped
review permits export of the recorded joint-target segment. Source identity,
control rate, target velocity limits, and remaining native steps are checked
before that segment is executed. Source observations then determine the next
modeling and planning step.

\subsection{Reusable Skills and Task-Time Adaptation}

Persistent experience allows agents to reuse earlier solutions. Voyager
accumulates executable skills through iterative feedback in
Minecraft; CaP-X synthesizes shared robot utilities from
successful rollouts~\citep{fu2026capx}. ASPIRE uses multimodal execution traces to
diagnose and repair robot programs, distilling validated repairs into a reusable
skill library and exploring alternatives through evolutionary
search~\citep{lu2026aspire}. RoboScript studies World In-Context Learning: an agent
rehearses from a demonstration, freezes the resulting semantic task memory, and
deploys that memory on new instances~\citep{fang2026roboscript}. This differs from
rehearsing the current instance and transferring its particular candidate
joint-target sequence.

Our framework maintains separate skill and scene-asset pools. Skills store
reusable procedural knowledge, while assets retain geometry and articulation
that must be registered against the current observation before reuse. Run-level
library versions are frozen, and agent-authored experience is distinguished
from independently reproduced skills. These mechanisms support reuse without
requiring policy-weight updates, while registration and source feedback keep
current-instance rehearsal grounded in new observations. We evaluate this
integrated workflow on a multi-capability manipulation benchmark~\citep{robodojo2026},
with the evaluation scope and controls described in \cref{sec:experiments}.

%% file: sections/method.tex
\section{Method}
\label{sec:method}

\begin{figure*}[htbp]
  \centering
  \includegraphics[width=\textwidth]{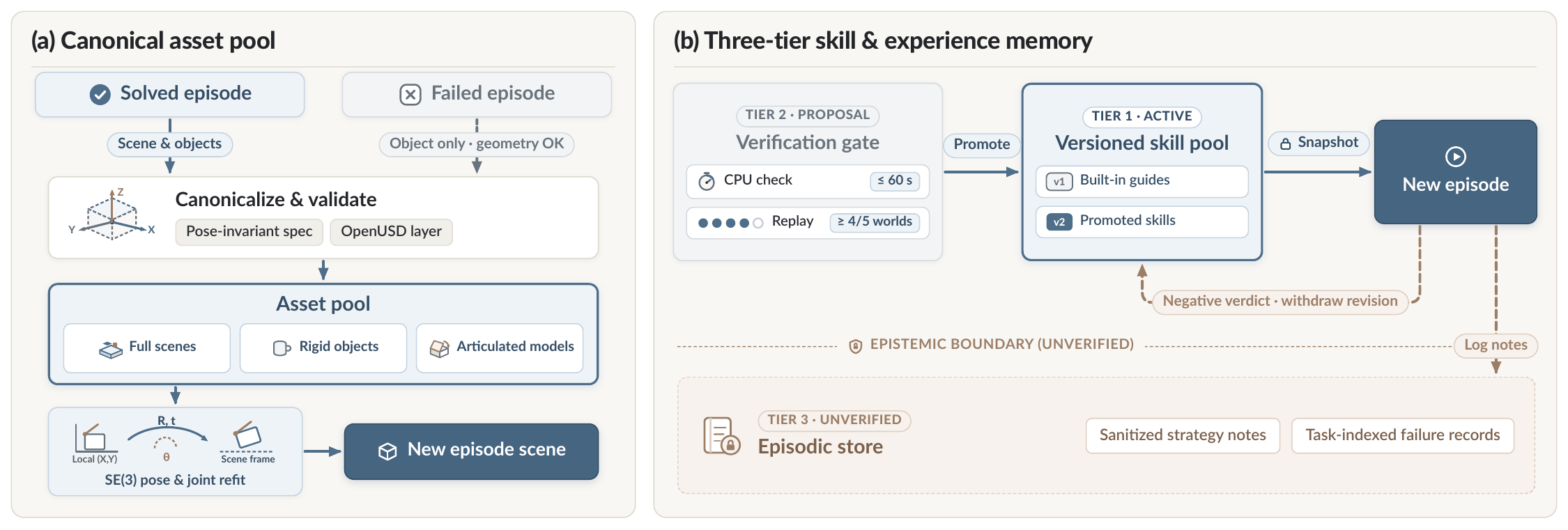}
  \caption{\textbf{Canonical asset pool and three-tier skill governance.}
  \textbf{(a)} Validated scenes and objects from successful episodes are
  archived with a canonical pose-invariant specification and a self-contained OpenUSD layer;
  a failed episode can contribute an individual object when evidence shows its geometry
  did not cause the failure, and reuse refits the asset via $\mathrm{SE}(3)$ registration and joint states.
  \textbf{(b)} Proposed procedures pass a Tier~2 CPU check and independent replay ($\ge 4/5$ worlds)
  before promotion to the Tier~1 versioned skill pool; each episode loads a run-frozen snapshot,
  evidenced negative verdicts withdraw faulty revisions, and unverified episodic notes remain isolated in Tier~3.}
  \label{fig:method-skill-governance}
\end{figure*}

StageCraft executes foundation-model manipulation policies through an iterative
\emph{observe--reconstruct--rehearse--transfer} loop rather than issuing exploratory
commands directly to the benchmark or physical robot
(\cref{fig:eva-env-rsi-architecture}).
At each closed-loop segment, the policy inspects calibrated visual and
proprioceptive observations from the guarded source environment, assesses whether an
existing physics sandbox remains geometrically aligned or requires scene reconstruction
(\cref{fig:method-scene-construction}), rehearses candidate 14-DoF bimanual motions
inside a resettable OpenUSD/\allowbreak PhysX sandbox, and transfers a velocity-checked,
single-use trajectory token back to the source world only after a scoped visual and
metric review passes (\cref{fig:method-sandbox-gate}). Across episodes, a canonical
OpenUSD scene-and-asset pool and a three-tier skill-and-experience store support
reuse while preserving strict provenance and snapshot boundaries
(\cref{fig:method-skill-governance}).

\subsection{Guarded Source-Environment Contract and Policy Isolation}
\label{sec:method-contract}

\paragraph{Observation identity and camera permissions.}
We consider a bimanual manipulation system with configuration
$\mathbf{q} \in \mathbb{R}^{14}$, ordered on the ARX~X5 platform as
$[\mathbf{q}_{\mathrm{L}}^{\top}, g_{\mathrm{L}}, \mathbf{q}_{\mathrm{R}}^{\top}, g_{\mathrm{R}}]^{\top}$
with 6-DoF arm joint vectors $\mathbf{q}_{\mathrm{L}}, \mathbf{q}_{\mathrm{R}} \in \mathbb{R}^6$
and normalized gripper commands $g_{\mathrm{L}}, g_{\mathrm{R}} \in \mathbb{R}$, following the benchmark action convention.
Every observation returned by the source wrapper is stamped with an immutable
identity tuple
\begin{equation}
  I_t = (\text{world instance},\; \text{frame},\; \text{world frame}),
  \label{eq:obs-identity}
\end{equation}
where the frame index increments monotonically whenever source-world state
advances. Multi-view RGB streams from the head and left/right wrist cameras are
mapped into a unified optical coordinate convention ($+x$ right, $+y$ down, $+z$ forward) via
\begin{equation}
  \mathbf{T}_{\mathrm{world}\leftarrow\mathrm{opt}}
  = \mathbf{T}_{\mathrm{world}\leftarrow\mathrm{cam}}
    \operatorname{diag}(1, -1, -1, 1).
  \label{eq:optical-frame}
\end{equation}
To prevent unintended oracle leakage across sensory settings, a permission-filtered
camera-geometry layer separates private host archives from agent-visible
payloads, independently gating camera intrinsics
$\mathbf{K}_c \in \mathbb{R}^{3\times 3}$, optical extrinsics
$\mathbf{T}_{\mathrm{world}\leftarrow\mathrm{opt}}$, and metric depth maps $D_c$.
In the reported evaluation, Depth Anything~3 (DA3)~\citep{ling2026depthanything3} jointly estimates metric optical-axis depth from synchronized head and wrist RGB images, their intrinsics, and their world-to-camera transforms. The agent receives no simulator ground-truth depth. When depth capture is disabled while camera calibration remains permitted, the camera layer
supports depth-free geometric queries via ray--plane intersection,
two-view stereo ray triangulation, local surface pixel scaling,
and finite-difference projection Jacobians. Reconstructed sandbox renders carry explicit
metadata distinguishing synthetic sandbox depth from depth estimated on source RGB.

\paragraph{Source motion interception and Python sandbox.}
Unlike direct code-as-policy harnesses,
the guarded backend intercepts all stateful robot primitives on
the source handle and raises a runtime exception unless control enters through
the single gated candidate-execution entry point, so exploratory actions cannot reach the
source world directly. Policy-authored Python executes inside an in-process
sandbox that forbids dynamic code generation and introspection, restricts
imports to pure-computation modules, and confines filesystem access to the
episode's public workspace. In the split-context (\emph{Mixed}) regime, a
role-context coordinator additionally partitions
operations between a \emph{modeler} thread (scene assessment, geometry
authoring, asset-pool operations) and an \emph{executor} thread (rehearsal,
review, reset, candidate transfer), exchanging only schema-validated,
length-bounded JSON handoffs.
Appendix~\ref{sec:appendix-sandbox-details} details these isolation rules.

\subsection{Observation-Driven Articulated Scene Construction and Adaptive Sync}
\label{sec:method-reconstruction}

\paragraph{Prompted 3D localization and metric surface fitting.}
Given public views at identity $I_t$, the agent localizes task-relevant objects,
handles, and support surfaces using text-prompted or pixel-coordinate-prompted
instance segmentation, caching low-precision visual
embeddings per image and retaining masks above confidence threshold $\tau_{\mathrm{seg}}$
\citep{kirillov2023sam,ravi2025sam2}. Valid depth pixels $(u,v)$ inside a mask or
region of interest are back-projected into the world frame:
\begin{equation}
  \mathbf{p}_{\mathrm{world}}(u,v)
  = \mathbf{o}_c + D_c(v,u)\,\mathbf{R}_c\,\mathbf{K}_c^{-1}[u,\; v,\; 1]^{\top},
  \qquad
  \mathbf{T}_{\mathrm{world}\leftarrow\mathrm{opt}}
  = \begin{bmatrix} \mathbf{R}_c & \mathbf{o}_c \\ \mathbf{0}^{\top} & 1 \end{bmatrix}.
  \label{eq:backproject}
\end{equation}
Tabletop support planes $(\hat{\mathbf{n}}, d)$ are estimated from masked 3D points
via outlier-trimmed singular value decomposition. Articulated containers (such as
multi-drawer cabinets) and manipulands are parameterized either from RGB-D surface
and handle regions of interest---solving a bounded nonlinear least-squares problem
over carcass pose, depth/width/height extents, and per-drawer prismatic extension
$q_j \ge 0$ using surface-normal front-panel classification, or through programmatic
multi-part authoring. Incremental observation updates
associate detected handles and front panels across
depth layers while maintaining honest measurement provenance: any prior joint whose
markers are occluded in $I_t$ is explicitly flagged as stale rather than
recorded as newly measured.

\begin{figure*}[t]
  \centering
  \includegraphics[width=\textwidth]{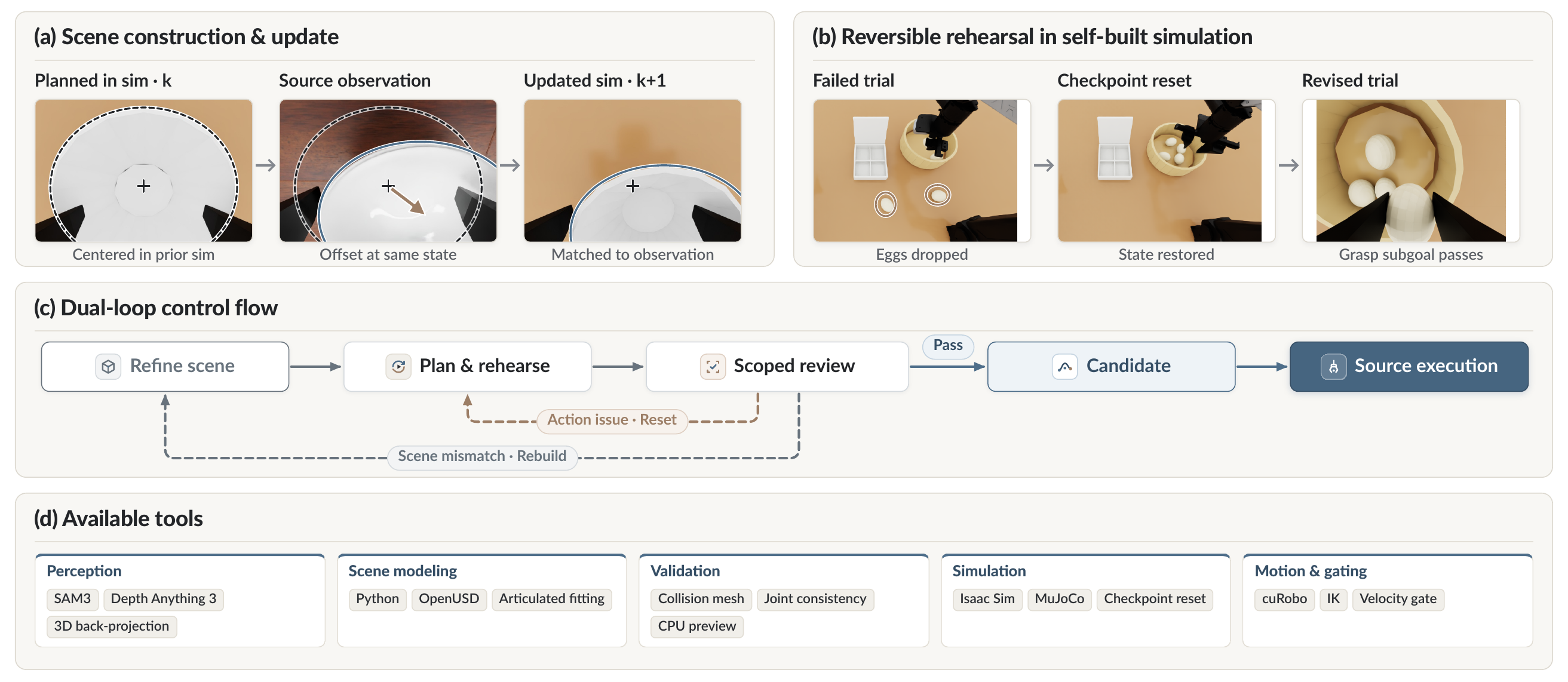}
  \caption{\textbf{Observation-grounded scene refinement and reversible action rehearsal.}
  \textbf{(a)} Camera-matched wrist views from the stack-bowls task
  (\emph{Planned in sim}, \emph{Source observation}, \emph{Updated sim}):
  the planned motion centers the bowl in prior simulation, real execution at
  the same robot state reveals an offset bowl pose and scale from earlier
  distant estimation, and updating the simulation re-aligns the scene to the
  latest observation.
  \textbf{(b)} Recorded egg-task views show a failed trial,
  checkpoint reset, and revised trial for the grasp subgoal (first two: head-camera crops; third: wrist view).
  \textbf{(c)} Dual-loop control flow: action issues trigger non-refunding reset and action revision;
  scene mismatches return to modeling; passing scoped reviews yield a single-use candidate
  subject to identity, velocity, and budget checks.
  \textbf{(d)} Tool categories and concrete tools available to the agent across perception,
  scene modeling, validation, simulation, and motion and gating.}
  \label{fig:method-scene-construction}
\end{figure*}

\paragraph{Self-contained OpenUSD authoring and kinematic validation.}
Authored scenes are compiled into self-contained metric OpenUSD stages
($1\,\mathrm{m/unit}$, $+Z$ up, static/dynamic friction $0.65/0.50$, zero
restitution, and convex-hull collision approximations)~\citep{openusd2024}, rejecting
any external file references or sublayers. Each rigid or articulated object is
represented as a tree of rigid parts connected by fixed, prismatic, or
revolute physics joints with finite stiffness, damping, and
travel limits $[q_{j,\min}, q_{j,\max}]$. Closed polyhedral convex-mesh
primitives are verified before export to have strictly positive convex-hull volume,
outward-oriented planar faces, and manifold edge degree two. For every articulated
joint connecting parent part $p$ and child part $c$ with local joint frames
$\mathbf{F}_p, \mathbf{F}_c \in \mathrm{SE}(3)$, zero-pose kinematic consistency is
enforced prior to simulation startup:
\begin{equation}
  \bigl\|\mathbf{T}_{p,0}\mathbf{F}_p - \mathbf{T}_{c,0}\mathbf{F}_c\bigr\|_{\infty}
  \le 10^{-7}.
  \label{eq:joint-consistency}
\end{equation}
Orthographic and camera-matched CPU preview renders allow visual
verification of part placement and joint axes before launching GPU physics
(\cref{fig:method-scene-construction}).

\paragraph{Adaptive assessment: rebuild versus zero-step reuse.}
Every new source observation $I_t$ invalidates prior planning readiness, review
gates, and unconsumed candidates (\cref{fig:method-scene-construction}, scene loop). The policy must
first assess the new observation $I_t$ with public evidence to choose between
rebuilding geometry and reusing the active sandbox:
\begin{itemize}[nosep,leftmargin=1.5em]
  \item \textbf{Scene import:} Launches an isolated self-built simulation
  sandbox from the newly authored OpenUSD stage matched to $I_t$, and verifies
  initial robot state parity against the source baseline:
  \begin{equation}
    \bigl\|\mathbf{q}_{\mathrm{sbx}} - \mathbf{q}_{\mathrm{src}}\bigr\|_{\infty} \le 10^{-5},
    \qquad
    \bigl\|\dot{\mathbf{q}}_{\mathrm{sbx}} - \dot{\mathbf{q}}_{\mathrm{src}}\bigr\|_{\infty} \le 10^{-5}.
    \label{eq:import-parity}
  \end{equation}
  \item \textbf{Sandbox reuse:} Avoids OpenUSD rebuild and
  simulator startup when static and articulated geometry remain consistent, requiring
  both joint proximity and agent-measured task-landmark agreement $\{\epsilon_{\ell}\}$:
  \begin{equation}
    \bigl\|\mathbf{q}_{\mathrm{sbx}} - \mathbf{q}_{\mathrm{src}}\bigr\|_{\infty} \le 0.02,
    \qquad
    0 \le \epsilon_{\ell} \le 0.02\,\mathrm{m}\;\;\forall \ell.
    \label{eq:reuse-gate}
  \end{equation}
  Upon passing \cref{eq:reuse-gate}, the sandbox synchronizes
  $(\mathbf{q}_{\mathrm{sbx}}, \dot{\mathbf{q}}_{\mathrm{sbx}})$ to the source state
  with zero physics steps and records a fresh checkpoint $\mathcal{C}_k$ while
  noting that unobserved object velocities are retained as priors rather than
  measured quantities.
\end{itemize}
In bimanual evaluations, both branches additionally verify tool-center-point
(TCP) and wrist-camera extrinsics alignment within $0.15\,\mathrm{m}$ position and
$60^{\circ}$ geodesic rotation tolerances before declaring the sandbox ready.

\subsection{Resettable Sandbox Rehearsal, Motion Synthesis, and Candidate Gate}
\label{sec:method-rehearsal}

\paragraph{Collision-aware motion synthesis and bounded PhysX rollout.}
Once the sandbox is declared ready at checkpoint $\mathcal{C}_k$, the policy plans and tests
actions solely on the sandbox robot interface. For collision-free arm motion,
the agent uses GPU-accelerated cuRobo trajectory optimization
\citep{sundaralingam2023curobo} over the 12 arm degrees of freedom while holding both
grippers fixed, modeling up to 64 workspace obstacles as oriented base-frame cuboids.
Generated trajectories (Cartesian or joint-space, with speed scaling $\alpha \in (0, 1]$) are interpolated to the
controller frequency $f_c$, verified to match the current start configuration within
$10^{-3}\,\mathrm{rad}$, and combined with damped-least-squares inverse kinematics
and gripper schedules for contact-rich phases. Each sandbox execution
accepts $T \in \{1,\dots,300\}$ finite
14-DoF absolute joint targets within joint limits
$[\mathbf{q}_{\min}-10^{-4}, \mathbf{q}_{\max}+10^{-4}]$, advances PhysX while
charging $T$ steps to the cumulative session counter $B_{\mathrm{sim}}$, and marks an effect as pending.

\begin{figure*}[htbp]
  \centering
  \includegraphics[width=\textwidth]{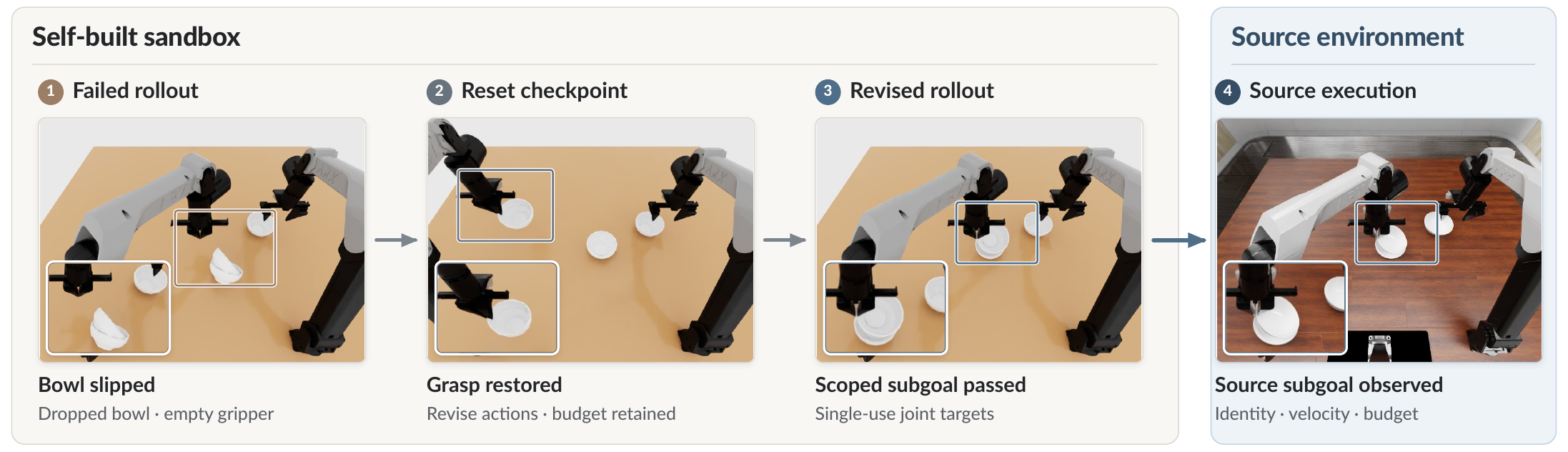}
  \caption{\textbf{A recorded rehearsal-to-source sequence.}
  The same stack-bowls segment shows a slipped bowl during long transit,
  checkpoint reset, revised shorter-transit rollout, and matched
  source-environment outcome; insets magnify the marked regions. Reset changes
  only the sandbox and refunds no budget. A scoped agent self-review produces a
  single-use candidate subject to identity, velocity (\cref{eq:velocity-gate}),
  and budget checks. The source frame shows the left bowl held squarely above
  the central bowl: evidence for this subgoal, not full-task success or
  hardware transfer.}
  \label{fig:method-sandbox-gate}
\end{figure*}

\paragraph{Scoped review, non-refunding checkpoint reset, and velocity-gated transfer.}
While an effect is pending, further sandbox motion and candidate export are
blocked until the policy submits a scoped review of the current post-rollout sandbox
observation. A valid review must declare an explicit scope
(a named subgoal or the full task), finite numeric
measurements, public visual and geometric evidence, and a boolean
verdict. Crucially, this verdict is recorded as an
agent self-review, not an
independent collision oracle or hardware safety certificate.
\begin{itemize}[nosep,leftmargin=1.5em]
  \item A failed review prevents candidate export. For an action error, the agent
  calls reset to restore $\mathcal{C}_k$ (joint positions and velocities checked within
  $10^{-5}$), clears the trial and revises its motion. If the modeled scene is at
  fault, the agent reassesses and rebuilds it before replanning. Neither path
  rewinds the source episode or refunds consumed sandbox steps.
  \item If the verdict is positive, candidate export verifies that the
  sandbox has not drifted since review and checks finite-difference arm velocities
  across the accumulated trial sequence
  $\mathbf{Q} = (\mathbf{q}_0, \mathbf{q}_1, \dots, \mathbf{q}_M)$ with
  $\mathbf{q}_0 = \mathbf{q}_{\mathrm{src}}$:
  \begin{equation}
    \max_{1 \le m \le M}
    \bigl|\mathbf{q}_{m,\mathcal{A}} - \mathbf{q}_{m-1,\mathcal{A}}\bigr|\, f_c
    \;\le\; \dot{\mathbf{q}}_{\max,\mathcal{A}} + 10^{-5},
    \label{eq:velocity-gate}
  \end{equation}
  where $\mathcal{A} = \{0,\dots,5\} \cup \{7,\dots,12\}$ indexes the 12 arm joints.
\end{itemize}
Passing \cref{eq:velocity-gate} emits an unconsumed candidate token bound to source identity
$I_t$ and control rate $f_c$ (\cref{fig:method-sandbox-gate}). Executing a candidate
verifies that the live source environment still matches
$(I_t, f_c)$ and that the configured budget permits the segment.
The session consumes the token before dispatch, applies targets in stored order
until the sequence ends or the source terminates, and logs each executed target.
Further motion requires a fresh source observation (\cref{alg:eva-rsi-loop}).

\begin{algorithm}[t]
  \caption{StageCraft Closed-Loop Episode Execution with Guarded Candidate Transfer}
  \label{alg:eva-rsi-loop}
  \small
  \begin{algorithmic}[1]
    \REQUIRE Guarded source world $\mathcal{W}_{\mathrm{src}}$, asset pool $\mathcal{P}$, optional skill library $\mathcal{L}_r$, budgets $(B_{\mathrm{src}}, B_{\mathrm{sim}})$
    \STATE Observe $O_0$ with source identity $I_0$; load a frozen skill snapshot only if cross-episode reuse is enabled
    \WHILE{not episode done \AND $B_{\mathrm{src}}, B_{\mathrm{sim}}$ not exhausted}
      \STATE $d \leftarrow$ assess$(I_t, \text{evidence})$ \hfill $\triangleright$ Invalidate prior candidate; choose rebuild vs.\ reuse
      \IF{$d = $ rebuild}
        \STATE Localize masks via prompted segmentation, back-project depth (\cref{eq:backproject}), optionally instantiate $\mathcal{P}$ with $\mathrm{SE}(3)$ pose, and author/fit OpenUSD (\cref{eq:joint-consistency})
        \STATE $\mathcal{C}_k \leftarrow$ import scene enforcing $\ell_\infty$ state parity $\le 10^{-5}$ (\cref{eq:import-parity}) and TCP/wrist alignment
      \ELSE
        \STATE $\mathcal{C}_k \leftarrow$ reuse scene$(I_t, \{\epsilon_\ell\})$ enforcing $\|\Delta\mathbf{q}\|_\infty \le 0.02$ and $\epsilon_\ell \le 0.02\,\mathrm{m}$ (\cref{eq:reuse-gate})
      \ENDIF
      \STATE Plan and rehearse a motion in $\mathcal{C}_k$; charge its steps to $B_{\mathrm{sim}}$
      \STATE Review the scoped effect using sandbox observations and measurements
      \IF{review passes}
        \STATE Check arm velocities (\cref{eq:velocity-gate}); bind a single-use candidate to $(I_t,f_c)$
        \STATE Verify live source identity, rate and budget; execute the candidate and observe $O_{t+1}$
      \ELSE
        \STATE Reset the sandbox and revise the action, or reassess and rebuild a mismatched scene
      \ENDIF
    \ENDWHILE
    \STATE Archive validated assets on native success; if shared memory is enabled, grade consulted skills and record experience
  \end{algorithmic}
\end{algorithm}

\subsection{Canonical Scene-Asset Pool and Versioned Skill Memory}
\label{sec:method-memory}

\paragraph{Canonical OpenUSD asset pool with $\mathrm{SE}(3)$ registration.}
To amortize 3D modeling across episodes without assuming identical layouts,
the scene-asset pool stores reusable whole scenes and standalone rigid or
articulated object fragments (\cref{fig:eva-env-rsi-architecture}). Before indexing,
each authored specification is mapped to a pose- and state-invariant canonical
representation by stripping world translations, yaw
offsets, dynamic joint positions, and edit history, enabling exact structural
deduplication alongside flattened, self-contained OpenUSD layers. Archiving into the
pool is provenance-gated: assets are saved automatically upon native source-world
task success. Without success, only individual assets can be saved, and only
with structured evidence that the failure was unrelated to their geometry.
To load an archived entry into a new episode, the agent must
supply an explicit $\mathrm{SE}(3)$ registration $\mathbf{T}_{\mathrm{scene}\leftarrow\mathrm{pool}}$,
current joint states, and public alignment evidence against $I_t$.

\paragraph{Three-tier separation of skills, proposals, and episodic notes.}
Inspired by iterative skill synthesis and verification,
the skill store maintains strict epistemic separation across three memory
tiers. \textbf{Tier~1} binds each episode to an immutable run-frozen library
snapshot; every consulted section must receive an evidence-backed verdict before
the run closes, and strongly evidenced negative verdicts withdraw the offending
revision from future snapshots. \textbf{Tier~2} keeps new or edited skills
inactive until they pass an isolated CPU check and an independent coordinator-
scheduled reproduction in which a fresh verifier run succeeds on at least
$4/5$ distinct native world instances. \textbf{Tier~3} separates explicitly unverified episodic strategy notes
from task-indexed failure records. Strategy-note sanitation rejects credentials,
paths, URLs, and raw trajectory arrays; failure records separately preserve the
reported reason, evidence, and resolution status.
Appendix~\ref{sec:appendix-skill-details} gives the full governance rules.

\FloatBarrier

%% file: sections/experiments.tex
\section{Experiments}
\label{sec:experiments}
\subsection{Experimental setup}
\label{sec:eval-protocol}
We evaluate GPT-6-Astra at high reasoning effort on 34 non-Open RoboDojo task families.
Each of the 12 generalization families has a standard and a randomized variant;
each remaining family has one entry. We evaluate each of the resulting 46 entries
once at layout~0 and seed~0. The native evaluator determines success and the terminal score on a 0--100 scale.
The head and two wrist RGB images, camera intrinsics and camera poses condition
Depth Anything~3 (DA3) to estimate metric depth for reconstruction.
The policy receives estimated depth without access to simulator depth maps.
All 46 entries run under a unified DA3 bimanual configuration with atomic scoped review, built-in skill guidance, and task scoring criteria.

\subsection{Native outcomes}
\label{sec:native-outcomes}
\Cref{tab:native-outcomes} summarizes StageCraft's native outcomes across the
four capability groups, including both entry-equal (micro) and capability-equal
(macro) aggregates. Without task-specific training or simulator depth, StageCraft
solves nearly half of the benchmark entries and makes measurable progress
(positive terminal score) on more than two-thirds. Micro and macro summaries
closely agree---as does the planned-frequency estimate in
\cref{sec:experiment-details}---showing that overall performance is insensitive
to how the larger Generalization split is weighted.

Performance varies systematically across capabilities. Memory and Generalization
achieve the strongest success rates, where explicit scene representation and
resettable rehearsal align well with tracking object state and handling layout
variation. Precision and Long-Horizon represent the main bottlenecks, but for
distinct reasons reflected in the gap between terminal score and success rate.
In Long-Horizon, terminal score substantially exceeds success rate because most
unsuccessful episodes still earn partial credit: the agent completes early
subgoals reliably, while residual errors compound over longer action chains and
prevent full completion. In Precision, by contrast, terminal score is the lowest
across all four capabilities alongside a modest success rate, pointing to tighter
sensitivity to depth-estimation error and contact tolerances.

\begin{table}[tbp]
\centering\small
\caption{Native outcomes by capability. Partial denotes an unsuccessful episode with positive terminal score.}
\label{tab:native-outcomes}
\begin{tabular}{lrrrrrr}
\toprule
Capability & Entries & Solved & Partial & Zero & SR (\%) & Score \\
\midrule
Generalization & 24 & 12 & 5 & 7 & 50.00 & 55.83 \\
Precision & 8 & 3 & 2 & 3 & 37.50 & 43.13 \\
Long-Horizon & 8 & 2 & 4 & 2 & 25.00 & 50.00 \\
Memory & 6 & 4 & 0 & 2 & 66.67 & 66.67 \\
\midrule
All entries (micro) & 46 & 21 & 11 & 14 & 45.65 & 54.02 \\
Capability macro & --- & --- & --- & --- & 44.79 & 53.91 \\
\bottomrule
\end{tabular}
\end{table}

\input{sections/da3-comparison}

\subsection{Performance across tasks}
\label{sec:exp-analysis}
\input{sections/experiment_failure_results}

The 46 records contain 34,753 native steps and 55,722 sandbox steps.
Median elapsed episode time is 88.8 minutes for successes and 133.2 minutes for
failures. These are observed wall times including tool calls, simulation and
waiting. Trial-level results and configuration provenance appear in
\cref{sec:experiment-details,tab:all-tasks}.

\begin{figure}[tbp]
  \centering
  \includegraphics[width=\linewidth]{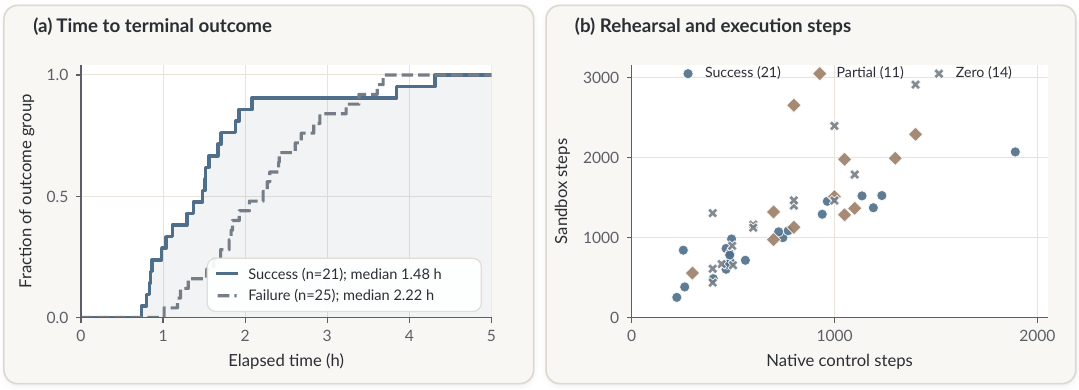}
  \caption{\textbf{Runtime and control workload for 46 DA3 instances.}
  (a) Empirical elapsed-time distributions for successful and unsuccessful instances, with median hours per group.
  (b) Each point pairs the native control steps and sandbox steps recorded for one instance. Partial credit denotes an unsuccessful instance with positive terminal score.}
  \label{fig:runtime-cdf}
\end{figure}

\subsection{Real-environment motion-command efficiency}
\label{sec:move-efficiency}
To quantify how rehearsal before execution reduces direct interaction with the target robot, we compare StageCraft's real-environment control steps and motion-command invocations against three public RoboDojo agent references (\cref{tab:move-comparison}).

First, matching episodes by task variant, layout~0, and seed~0 against the \href{https://huggingface.co/datasets/Agent-as-Policy/agent-as-policy-sim/tree/0286d531c69037c3a23f25784cc010a58eb20375}{released trajectories} of Agent-as-Policy~\citep{jia2026agentpolicy}, StageCraft uses fewer native control steps on every one of the four jointly solved Memory instances (averaging 681 versus 774, a 12.0\% reduction). Across the 17 shared successes among all 46 matched instances, StageCraft averages 23.6 atomic native dispatches per episode---of which 13.2 are \texttt{move} segments (approach, transport, or withdrawal)---compared with 38.5 primitive action commands (29.8 arm-movement commands, excluding gripper-only actions) for Agent-as-Policy, reducing direct arm-movement commands by 55.7\%.

Second, matching against the \href{https://huggingface.co/datasets/YuMoool/astra-robodojo-rollouts}{released RoboDojo rollout records} (10 tasks $\times$ 5 cases) of direct GPT-6 Astra and $\pi_{0.5}$+GPT-6 Astra, direct GPT-6 Astra averages 162.0 action decisions (176 and 148; 144.5 across solved cases) on the two shared layout-0/seed-0 successes versus StageCraft's 26.5 atomic dispatches (12.5 \texttt{move}). On the four shared successes with $\pi_{0.5}$+GPT-6 Astra, the baseline averages 68.5 decisions (51.2 across solved cases) versus StageCraft's 25.8 atomic dispatches (14.0 \texttt{move}).

Third, as an unmatched paper-level aggregate over 1,020 non-Open test episodes, HexaShell~\citep{hexashell2026} reports 161.6 robot calls per episode without skills (134.3 with skills), of which 41\%--43\% are \texttt{goto} arm moves ($\approx$66--69 without skills and $\approx$55--58 with skills), compared with StageCraft's 46-instance overall mean of 27.5 atomic native dispatches (15.2 \texttt{move}) and 25.0 dispatches (13.4 \texttt{move}) across solved instances. Across both paired shared-success comparisons and overall summaries, rehearsing trajectories in a self-built simulation consistently cuts direct robot action and arm-movement commands while preserving per-subgoal observation and safety gating.

\begin{table}[tbp]
\centering\small
\caption{Summary of real-environment motion command invocations per episode on RoboDojo across public agent references. Top: head-to-head on identical layout-0/seed-0 shared successes. Bottom: overall averages across each method's evaluated episodes (solved / all; unmatched protocols across sources).}
\label{tab:move-comparison}
\begin{tabular}{llrr}
\toprule
Method & Scope & Action / API calls & Arm-move (\texttt{move}/\texttt{goto}) \\
\midrule
\multicolumn{4}{l}{\emph{Paired head-to-head on shared layout-0/seed-0 successes}} \\
StageCraft vs.\ Agent-as-Policy~\citep{jia2026agentpolicy} & 17 shared & 23.6 vs.\ 38.5 & 13.2 vs.\ 29.8 \\
StageCraft vs.\ GPT-6 Astra (direct) & 2 shared & 26.5 vs.\ 162.0 & 12.5 vs.\ 162.0 \\
StageCraft vs.\ $\pi_{0.5}$+GPT-6 Astra & 4 shared & 25.8 vs.\ 68.5 & 14.0 vs.\ 68.5 \\
\midrule
\multicolumn{4}{l}{\emph{Overall summary across evaluated episodes (solved / all)}} \\
\textbf{StageCraft (ours)} & 46 episodes & \textbf{25.0 / 27.5} & \textbf{13.4 / 15.2} \\
Agent-as-Policy~\citep{jia2026agentpolicy} & 46 matched & 41.4 / 49.3 & 32.5 / 39.6 \\
GPT-6 Astra (direct) & 50 episodes & 144.5 / 154.6 & 144.5 / 154.6 \\
$\pi_{0.5}$ + GPT-6 Astra & 50 episodes & 51.2 / 75.5 & 51.2 / 75.5 \\
HexaShell (no skills / skills)~\citep{hexashell2026} & 1,020 all & 161.6 / 134.3 & $\approx$66--69 / $\approx$55--58 \\
\bottomrule
\end{tabular}
\end{table}

%% file: sections/da3-comparison.tex
\begin{table*}[t]
  \centering
  \caption{Published RoboDojo benchmark results and the StageCraft mini set. All columns are percentages except terminal score (0--100). Macro averages weight the four non-Open capabilities equally. Within Generalization, the benchmark protocol averages its standard and randomized splits. Best results per column are in \textbf{bold} and second-best are \underline{underlined}. $^{*}$Marked in RoboDojo evaluation records for deviating from the updated agent protocol.}
  \label{tab:da3-public-comparison}
  \small
  \begin{tabular*}{\textwidth}{@{\extracolsep{\fill}}llrrrrrr@{}}
    \toprule
    Method & Track & Gen. SR & Prec. SR & Long-hor. SR & Mem. SR & Macro SR & Macro score \\
    \midrule
    Motubrain 2.0 & WAM & 39.17 & 35.83 & 35.75 & 52.89 & 40.91 & 49.95 \\
    Era0-Preview & VLA & 36.06 & 31.83 & \underline{38.42} & 53.89 & 40.05 & 46.23 \\
    VPP2 & WAM & 29.50 & 35.17 & 37.00 & 55.56 & 39.31 & 47.93 \\
    \midrule
    PyRUA-Lean$^{*}$ & Agent & \underline{43.17} & \textbf{38.25} & \textbf{43.75} & \textbf{68.33} & \textbf{48.37} & \textbf{53.94} \\
    WorldScape-R$^2$SI & Agent + WAM & 35.83 & 15.50 & 34.25 & 63.67 & 37.31 & 45.93 \\
    GPT-6 Astra & Agent & 30.50 & 4.00 & 8.25 & 38.67 & 20.36 & 27.63 \\
    DeepSeek V4.1 Flash & Agent & 1.67 & 0.00 & 0.00 & 1.67 & 0.84 & 2.12 \\
    GPT-5.5 & Agent & 0.00 & 0.00 & 0.00 & 1.67 & 0.42 & 0.70 \\
    \midrule
    \textbf{StageCraft} & Agent (mini set) & \textbf{50.00} & \underline{37.50} & 25.00 & \underline{66.67} & \underline{44.79} & \underline{53.91} \\
    \bottomrule
  \end{tabular*}
\end{table*}

Table~\ref{tab:da3-public-comparison} contextualizes StageCraft against published agent baselines reporting four-capability macro results, PyRUA-Lean (marked with an asterisk in the RoboDojo evaluation records for deviating from the updated agent protocol), and three representative simulation policies (WAM and VLA) for cross-track context. Because StageCraft evaluates a single layout and seed per entry, matching capability weights supports a descriptive comparison rather than a strict matched-episode ranking; the accompanying CSV contains the complete selection and identifies score-only reference entries.

Three conclusions emerge from this comparison. First, explicit scene reconstruction and pre-execution rehearsal yield a substantial gain over the underlying foundation model: built on GPT-6 Astra, StageCraft more than doubles its base model's macro success rate and improves across every capability, with the largest relative lifts on Precision and Long-Horizon where direct image-conditioned agent baselines struggle most. Second, among structured agent systems, StageCraft outperforms the public agent-plus-world-model baseline WorldScape-R$^2$SI overall---driven by clear margins in Precision and Generalization where explicit 3D geometry provides tighter contact grounding than learned rollouts, while WorldScape-R$^2$SI retains an edge on Long-Horizon completion. Relative to PyRUA-Lean$^{*}$, StageCraft matches macro terminal score and leads on Generalization, while trailing in macro success rate mainly because its Long-Horizon episodes more often terminate with partial credit rather than full completion. Third, relative to the separately listed trained WAM and VLA policies, StageCraft reaches competitive aggregate performance on this mini set without task-specific demonstrations, supporting rehearsal-based planning as a training-free complement to learned policies.

%% file: sections/experiment_failure_results.tex
Memory has the highest observed success rate (4/6). Six of eight long-horizon tasks earned a positive score, but only two reached native success.
For instance, organizing the table and playing tic-tac-toe each earn 75/100
without satisfying the success condition. Within Generalization, six standard
and six randomized variants succeed. A single seed per variant limits
inference about robustness to unseen layouts.

%% file: sections/experiment_details.tex
\section{Evaluation records and configuration}
\label{sec:experiment-details}
We evaluate one completed native episode for each selected architecture, model,
task, layout, and seed configuration.
All episodes use the self-built simulation for rehearsal. Thirty entries support graded scoring. For the other 16,
the native result files record binary terminal scores of 0 or 100.

The planned evaluation schedule assigns each of the 24 generalization variants weight 25 and
each of the 22 remaining entries weight 50. Applying these planned frequencies
to the observed outcomes gives 44.12\% success and 53.38/100. The weight sum
of 1,700 counts planned evaluations, while the observed sample remains 46.
The source table is \path{data/experiments/robodojo-da3-scene0.csv}.

\input{sections/experiment_task_results}

\section{Guarded Backend Sandboxing and Role Isolation Details}
\label{sec:appendix-sandbox-details}

This appendix details the isolation rules summarized in
\cref{sec:method-contract}. Policy-authored Python cells execute inside an
in-process AST and builtin sandbox that forbids dynamic code
generation, evaluation, and compilation, blocks Python frame and
class-hierarchy introspection, restricts imports to pure-computation modules
and workspace files, and confines filesystem access to the episode's public
workspace. When configured in the split-context (\emph{Mixed}) regime, the
role-context coordinator partitions operations between a
\emph{modeler} thread (restricted to scene assessment, geometry authoring,
fitting, import/reuse, and asset-pool operations) and an \emph{executor}
thread (restricted to rehearsal, review, reset, and candidate transfer),
exchanging only schema-validated JSON handoffs bounded to 3{,}000 characters
without sharing raw role transcripts. Interception covers single-step and multi-step
motion commands, gripper actuation, and the
native reset primitive; all raise immediate runtime exceptions unless control
enters through the gated candidate-execution entry point.

\section{Skill Governance Rules}
\label{sec:appendix-skill-details}

This appendix details the three-tier governance rules summarized in
\cref{sec:method-memory}. \textbf{Tier~1 (run-frozen active skills):} at
episode start, each run binds the agent to an immutable library
snapshot combining built-in tool guides
and coordinator-promoted learned skills; every consulted section is logged,
and the run must submit an evidence-backed verdict (useful,
not applicable, misleading, or wrong) before
closing, where negative verdicts with at least 40 characters of specific
evidence withdraw that learned revision from future snapshots without
mutating historical runs. \textbf{Tier~2 (reproduction-gated proposals):}
skills authored by a \emph{discoverer} run remain inactive until they pass
(i)~an isolated CPU-only check (timeout $\le 60$\,s, GPU
disabled) and (ii)~independent coordinator-scheduled reproduction in which a
fresh \emph{verifier} run executes at most two program attempts across five
distinct native simulator world instances; a proposal becomes promotable only
if reading compliance holds, the check outcome is sound, and at least one
attempt achieves $\ge 4/5$ native successes. \textbf{Tier~3 (scrubbed
episodic records):} generalizable strategy notes and task-indexed failure
records reside in separate, explicitly unverified tables; all text entries
pass static sanitizers that reject credentials, filesystem paths, URLs, and
raw numeric trajectory arrays.

%% file: sections/experiment_task_results.tex
\begingroup\small
\setlength{\tabcolsep}{4pt}
\begin{longtable}{@{}lrrrrr@{}}
\caption{Native terminal outcomes and recorded workload, layout 0 and seed 0 for every entry.}\label{tab:all-tasks}\label{tab:failed-termination}\\
\toprule
Task entry & Solved & Score & Native steps & Sandbox steps & Minutes \\\midrule\endfirsthead
\toprule
Task entry & Solved & Score & Native steps & Sandbox steps & Minutes \\\midrule\endhead
\bottomrule\endlastfoot
\texttt{arrange\_largest\_number} & 1 & 100 & 745 & 997 & 88.8 \\
\texttt{arrange\_largest\_number\_random} & 0 & 30 & 1049 & 1976 & 138.0 \\
\texttt{build\_tower} & 0 & 30 & 1049 & 1283 & 144.5 \\
\texttt{classify\_objects} & 1 & 100 & 771 & 1084 & 124.9 \\
\texttt{cover\_blocks} & 1 & 100 & 465 & 863 & 82.1 \\
\texttt{deposit\_coin} & 1 & 100 & 261 & 382 & 47.8 \\
\texttt{fasten\_screws} & 1 & 100 & 1891 & 2068 & 230.8 \\
\texttt{fill\_egg\_holder} & 0 & 10 & 699 & 973 & 108.3 \\
\texttt{fill\_pen\_holder} & 0 & 0 & 1099 & 1785 & 174.7 \\
\texttt{fold\_clothes} & 1 & 100 & 484 & 798 & 59.0 \\
\texttt{fold\_clothes\_random} & 0 & 0 & 495 & 895 & 133.2 \\
\texttt{hang\_mugs} & 0 & 15 & 799 & 2650 & 170.2 \\
\texttt{hang\_mugs\_random} & 0 & 0 & 799 & 1398 & 115.7 \\
\texttt{imitate\_sorting\_sequence} & 1 & 100 & 1233 & 1523 & 113.0 \\
\texttt{insert\_key} & 0 & 15 & 299 & 555 & 60.8 \\
\texttt{insert\_tubes} & 1 & 100 & 487 & 693 & 115.4 \\
\texttt{make\_kong} & 0 & 0 & 599 & 1160 & 96.9 \\
\texttt{make\_toast} & 0 & 0 & 1399 & 2908 & 216.6 \\
\texttt{make\_toast\_random} & 0 & 25 & 1399 & 2288 & 144.9 \\
\texttt{match\_and\_pick\_from\_conveyor} & 1 & 100 & 465 & 603 & 44.2 \\
\texttt{organize\_table} & 0 & 75 & 999 & 1509 & 220.9 \\
\texttt{pack\_objects\_into\_box} & 0 & 50 & 1299 & 1989 & 193.8 \\
\texttt{pack\_objects\_into\_box\_random} & 1 & 100 & 1135 & 1519 & 93.5 \\
\texttt{play\_Xylophone} & 0 & 0 & 499 & 654 & 102.1 \\
\texttt{play\_stacking\_toy} & 1 & 100 & 1191 & 1371 & 258.9 \\
\texttt{play\_tic\_tac\_toe} & 0 & 75 & 1099 & 1364 & 123.1 \\
\texttt{plug\_in\_charger} & 0 & 0 & 399 & 436 & 72.7 \\
\texttt{pour\_balls\_into\_vase} & 0 & 0 & 599 & 1122 & 109.7 \\
\texttt{pour\_liquid\_into\_cup} & 0 & 0 & 399 & 1304 & 92.0 \\
\texttt{pour\_liquid\_into\_cup\_random} & 1 & 100 & 254 & 841 & 62.3 \\
\texttt{press\_by\_number} & 0 & 0 & 443 & 668 & 78.4 \\
\texttt{push\_T} & 1 & 100 & 222 & 252 & 51.9 \\
\texttt{push\_T\_random} & 1 & 100 & 483 & 780 & 90.8 \\
\texttt{put\_bottles\_into\_dustbin} & 0 & 40 & 699 & 1319 & 110.7 \\
\texttt{sort\_nesting\_dolls\_by\_size} & 1 & 100 & 939 & 1290 & 102.4 \\
\texttt{sort\_nesting\_dolls\_by\_size\_random} & 1 & 100 & 964 & 1451 & 100.1 \\
\texttt{stack\_blocks} & 1 & 100 & 402 & 485 & 50.1 \\
\texttt{stack\_blocks\_random} & 1 & 100 & 470 & 666 & 50.8 \\
\texttt{stack\_bowls} & 1 & 100 & 492 & 981 & 66.8 \\
\texttt{stack\_bowls\_random} & 1 & 100 & 724 & 1070 & 90.9 \\
\texttt{store\_laptop\_and\_headphones} & 0 & 0 & 799 & 1463 & 156.6 \\
\texttt{store\_laptop\_and\_headphones\_random} & 0 & 20 & 799 & 1127 & 161.0 \\
\texttt{swap\_T} & 0 & 0 & 399 & 610 & 70.5 \\
\texttt{swap\_blocks} & 1 & 100 & 560 & 715 & 77.3 \\
\texttt{sweep\_blocks} & 0 & 0 & 999 & 2393 & 203.2 \\
\texttt{sweep\_blocks\_random} & 0 & 0 & 999 & 1461 & 136.1 \\
\end{longtable}
\endgroup